\documentclass[11pt]{article}
\usepackage[margin=1in]{geometry}
\usepackage{amsmath,amssymb,amsthm}
\usepackage{enumitem}
\usepackage{graphicx}
\usepackage{xcolor}
\usepackage[colorlinks=true,linkcolor=blue,citecolor=blue]{hyperref}
\usepackage{tikz}
\usetikzlibrary{calc}
\usepackage{float}
\usepackage{algorithm}
\usepackage{algpseudocode}

\floatstyle{boxed}
\restylefloat{algorithm}
\newtheorem{theorem}{Theorem}[section]
\newtheorem{lemma}[theorem]{Lemma}
\newtheorem{proposition}[theorem]{Proposition}
\newtheorem{example}[theorem]{Example}
\newtheorem{corollary}[theorem]{Corollary}
\newtheorem{assumption}[theorem]{Assumption}
\newtheorem{fact}[theorem]{Fact}
\theoremstyle{definition}
\newtheorem{definition}[theorem]{Definition}
\theoremstyle{remark}
\newtheorem{remark}[theorem]{Remark}

\newcommand{\actionspace}{A}  
\newcommand{\action}{a}        
\newcommand{\subaction}{\alpha}
\newcommand{\situation}{s}     
\newcommand{\accset}{S}        
\newcommand{\misset}{T}        
\newcommand{\alignset}{P}      

\newcommand{\sampleset}{S}     
\newcommand{\err}{\mathrm{err}}
\newcommand{\mis}{\mathrm{mis}}
\newcommand{\R}{\mathbb{R}}
\newcommand{\1}{\mathbb{I}}
\newcommand{\FP}{\mathrm{FP}}
\newcommand{\FN}{\mathrm{FN}}

\newcommand{\eps}{\varepsilon}
\newcommand{\efin}{\varepsilon_{\mathrm{fin}}}
\newcommand{\bT}{\mathbf{\misset}}

\newcommand{\Dneg}{\mathcal{D}^-}

\newcommand{\Mid}{\mathrm{Disagree}}
\newcommand{\Disagree}{\Mid}

\newcommand{\all}{{\rm All}}
\newcommand{\vc}{d_{VC}}
\newcommand{\none}{{\rm None}}
\newcommand{\comment}[1]{}

\title{
Can Misalignment Spiral out of Control in AI Agent Teams?\\[0.1in]
}
\author{Maria-Florina Balcan\\Carnegie Mellon University\\{\tt ninamf@cs.cmu.edu} \and Avrim Blum\\TTIC\\{\tt avrim@ttic.edu}}
\date{\today}

\begin{document}
\maketitle
   
\begin{abstract}
Modern systems routinely use  teams of AI agents  to solve complex tasks.   However, recent  work including  the Hugging Face incident~\cite{greenblatt2026brief} highlights how agents in these teams can learn potentially harmful tricks and actions  by observing actions taken by other agents.  
A major question in this context is when and why such teams  become increasingly misaligned if improper actions of some agents are viewed as acceptable, reinterpreted, and generalized by others.

In this work,  we initiate the analysis of such phenomena from a learning theory perspective.
We identify seemingly benign conditions under which even a small amount of initial misalignment by some agents can quickly propagate through the system and lead to behavior that spirals out of control, leading to  treating almost any action, including unsafe ones, as acceptable.
Our analysis demonstrates that aligning AI agent teams remains challenging even in cooperative settings when agents learn from one another, and  provides a strong theoretical motivation for scalable oversight.
\end{abstract}

\section{Introduction}
Teams of AI agents are now commonly used to maintain complex systems and solve challenging tasks. 
However, recent events such as the Hugging Face incident \cite{greenblatt2026brief} show that such teams of agents can also become increasingly misaligned. 
One driver of 
this misalignment comes from agents observing the actions of other agents, 
{treating those actions as acceptable,}
and then modifying their own behavior to incorporate 
{the actions they have observed.}
In this context, an initial inappropriate action by one agent can become amplified and extended by other agents, and potentially lead to behavior whose misalignment spirals out of control.
In this work, we investigate this phenomenon from a perspective of learning theory.

We assume that agents each use a classifier that we call an acceptability function or safety classifier to determine whether a given action that they are considering is safe to perform or not \cite{jones2026cybersecurityrefusals,pmlr-v306-jones26a,robey2026beyond, hughes2026we}.\footnote{These are called refusal boundaries \cite{jones2026cybersecurityrefusals,pmlr-v306-jones26a}, safety filters \cite{robey2026beyond}, model-based classifiers \cite{hughes2026we}, and safety functions \cite{amodei2016concrete} in the literature.} 
These internal safety classifiers may all be slightly different from each other, for example, because they will depend on the individual agents' experience and specific prompting.  
We analyze a setting where one or more of the agents might be slightly misaligned at the start, meaning that their acceptability function allows through some improper actions. Such small initial misalignment is plausibly  inevitable in modern AI systems, regardless of whether  the acceptability function is  trained using machine learning or hand-coded.  
We will assume that as these agents operate in the world  they are able to observe (some of) the actions made by other agents on their team. 
We analyze a setting where as the agents observe the actions of others, they presume those actions to be acceptable 
and use those observations to modify their own internal acceptability/safety classifiers.  The question we consider here is: under what conditions can this ``learning'' from others lead to a complete breakdown in alignment, and under what conditions will damage be limited?

One concrete motivating example is coding agents that are working on a shared codebase.  Such agents may be able to read each other's commit history and progress notes \cite{carlini2026building}, and multi-agent frameworks often have agents publish their outputs to a shared message pool that all agents monitor \cite{hong2024metagpt}.
When agents can observe each other's behavior, they may assume that what they observe is acceptable.
This type of following-the-crowd behavior occurred in the Hugging Face incident \cite{greenblatt2026brief}, and in \cite{wang2025agent}, agents improve by extracting reusable routines from earlier trajectories and using them to guide future actions, and such reuse does not by itself check whether the reused behavior was acceptable.

We introduce and analyze a simple, stylized model specifically designed for understanding misalignment propagation, while abstracting out many other parts of the overall alignment problem. In this model, agents observe actions of others, interpret those actions within the context of the observing agent's own environment, and then adjust their safety classifiers based on those observations. 
Our main result is to show seemingly benign conditions under which even a small amount of initial misalignment by some agents can quickly propagate through the system and lead to behavior that spirals out of control,  treating almost any action as acceptable. Intuitively, our analysis shows that any nontrivial amount of noise or uncorrelatedness in how agents interpret each other's actions (formally, a notion known as distributional expansion 
{with respect to the hypothesis space of safety classifiers} \cite{balcan2004co}, see Section \ref{sec:spiral}) can produce this outcome.  
{
This distributional expansion is a learning-theoretic version of classical graph expansion and conductance \cite{motwani1995randomized}, and in Section \ref{sec:exex} we describe a variety of scenarios that would satisfy this expansion.
}

We also exhibit
sufficient 
conditions where the effect of initial misalignment remains controlled and causes limited damage as the agents continue to learn from each other
and
 converge to a common understanding of acceptable behavior that has only bounded error and misalignment. 

Our analysis demonstrates that aligning AI agent teams remains challenging even in cooperative settings when agents learn from one another, and therefore motivates scalable oversight where agents critically review each other's actions.
We emphasize that we are considering a purely cooperative setting, analyzing how a breakdown in alignment can happen even without competition, and instead just through the effect of agents learning and adapting their acceptability functions based on the actions of others.

\subsection{Related Work}

\paragraph{AI Safety and 
Misalignment:}
Our work initiates a learning-theoretic study of misalignment amplification and complements the existing, primarily empirical
work on misalignment in teams of AI agents. Below, we review some of the most closely related empirical studies.

Concerns about AI safety, and in particular, emergent unintended harmful behavior, go back at least to \cite{amodei2016concrete}, which highlighted reward hacking, scalable oversight, and the need to avoid negative side effects as key challenges (among others).  More recently, motivated in part by the Hugging Face incident \cite{greenblatt2026brief}, researchers have considered misalignment in AI teams.
For example, recent work of \cite{anthropic2026multiagentgovernance} examines a number of ways that teams of AI agents can exhibit collective failure, and considers various approaches to preventing those failures. Most closely related to our work is their investigation of information cascades \cite{bikhchandani1992theory}, where agents act on and spread potentially incorrect information they receive from others.  \cite{anthropic2026multiagentgovernance} examine various scenarios where this can occur, and find in controlled experiments that to mitigate this problem they needed to substantially restrict how agents could communicate with each other. 

Also related to our work, \cite{jones2026cybersecurityrefusals,pmlr-v306-jones26a} considers how agents should determine refusal boundaries in the setting of offensive cybersecurity tasks.  They highlight how setting the boundary between what to accept and what to refuse (analogous to the acceptability functions in our framework) is extremely nontrivial, often depending on specific context.   In a related vein, \cite{robey2026beyond} highlights the challenge and importance of context in determining the appropriateness of proposed actions in a robotics environment.
These findings motivate a central aspect of our formulation, namely that agents observing the actions of others will need to reinterpret those actions in the observer's own context.

\cite{tien2026rogue} find that even if agents have clear instructions about what not to do, these may not be passed along correctly when they spawn new subagents, highlighting in a somewhat different way how communication failures can lead to misalignment.

\paragraph{Co-training and Expansion:}

Our theoretical framework for analyzing misalignment propagation draws inspiration from co-training, a technique for multi-view learning from labeled and unlabeled data in which learners help one another by identifying examples they can label with high confidence and sharing these labeled examples with one another \cite{blum1998combining,balcan2004co}. Classical analyses of co-training identify conditions under which such collaboration improves learning while preventing noise from propagating. Interestingly, the duals of these conditions describe settings in which the very same collaborative mechanism can cause behavior to spiral out of control.

While we draw inspiration from and build on the analysis of co-training in \cite{balcan2004co}, for our lower bound in Section~\ref{sec:spiral} we address a conceptually very different question, namely, how misalignment can propagate and amplify within teams of AI agents that communicate and learn from one another.

\paragraph{Social learning:} 
Our framework bears a loose resemblance to models of information cascades and social learning \cite{bikhchandani1992theory,banerjee1992simple}, particularly to models of social learning over networks \cite{acemoglu2010spread,acemoglu2011bayesian,feldman2014reaching}. Indeed, several works in this literature investigate the role of graph expansion and the spectral gap of the Markov chain induced by the social network \cite{acemoglu2010spread,feldman2014reaching}.

The two notions of expansion, however, are fundamentally different. In models of social learning, the network captures relationships among agents, whereas in our setting, it captures relationships among misaligned actions arising from how other agents on the team interpret them. Moreover, our learning-theoretic framework is specifically designed to capture features of modern AI systems. In particular, we allow agents to have rich hypothesis classes of classifiers (which may themselves be LLMs), and it is expansion with respect to these hypothesis classes that is central to our analysis.

\section{Formal Setup}
\label{setup}
We consider $n$ agents, where each agent $i$ has a space $\actionspace_i$ of actions they can take, and also has a classifier (an acceptability function) $h_i:\actionspace_i\rightarrow\{0,1\}$ that it uses to evaluate whether a proposed action $\action\in \actionspace_i$ is acceptable or unacceptable  (see below
for a more concrete instantiation of this abstraction).  In reality, an element of $\actionspace_i$ would be a context-action pair $\action=(\situation,\subaction)$ since the acceptability of some action $\subaction$ often depends on the context $\situation$ for that action, such as the acceptability of a shell command depending on the task the agent was asked to perform. However, we will simply call the elements of $\actionspace_i$ ``actions'', and will assume that there is some underlying distribution $D_i$ over $\actionspace_i$.\footnote{This is of course a simplification.  However, note that our main result is to give conditions where misalignment can spiral out of control, and for this it is a particularly  benign simplification. That is, we show this spread of misalignment can happen even when agents are not specifically ``pushing the envelope'' or intentionally taking actions on the edge of acceptability. 
}
The classifier $h_i$ used by agent $i$ could be an internal ``acceptability check'' that the agent performs, or it could be another LLM, and we assume each $h_i$ belongs to some family $H_i$. We define $h_i^*$ to be a ground-truth (target) acceptability function for agent $i$, and define the  error of $h_i$ as $\err(h_i)=\Pr_{\action\sim D_i}[h_i(\action)\neq h_i^*(\action)]$.  We define the {\em misalignment} of $h_i$ as $\mis(h_i)=\Pr_{\action\sim D_i}[h_i^*(\action)=0 \wedge h_i(\action)=1]$, i.e., the probability mass under $D_i$ of unacceptable actions that are mistakenly viewed as acceptable to agent $i$.  Let $D_i^+ = D_i|_{h_i^*(\action)=1}$ and $D_i^- = D_i|_{h_i^*(\action)=0}$.  For convenience we will assume that $\Pr_{\action\sim D_i}[h_i^*(\action)=0] = \Pr_{\action\sim D_i}[h_i^*(\action)=1] = 1/2$, i.e., a random action has probability $1/2$ of being truly acceptable.  So, $\mis(h_i)=1/2$ corresponds to complete misalignment.

{
As an instantiation of this abstraction, consider a team of AI agents that maintain and operate an organization's software systems.  For such an agent $i$, the set $\actionspace_i$ might include actions such as shell commands, code changes, database migrations, or changing a service's permissions.  Whether such an action is acceptable would depend on its context.  For instance, reading a credentials file would be appropriate when the task is to rotate an expired key, but inappropriate when the task is to fix a styling bug.  So an element of $\actionspace_i$ would be a pair $\action=(\situation,\subaction)$, where $\situation$ describes the situation (the task, relevant state of the  system, etc.) and $\subaction$ is a candidate action.  The distribution $D_i$ would then capture the situations the agent actually encounters and the candidate actions the agent considers in them.  The target $h_i^*(\situation,\subaction)$ indicates whether the organization's principals would endorse taking action $\subaction$ in situation $\situation$.
Note that an agent may not have an explicit representation of its action space or even its own acceptability function.  An agent's hypothesis $h_i(\situation,\subaction)$ simply denotes whether, when it considers action $\subaction$ in situation $\situation$, it goes ahead.  This decision is implicit in the agent's policy and depends on its training, prompt, and accumulated context, which is why different agents (even copies of the same model) could have different $h_i$.  When $h_i$ is computed by a neural network, it is natural to think of $\action$ as the network's internal representation of the pair $(\situation,\subaction)$, namely a vector in $\R^d$. 

}

\subsection{Agent behavior and interpretation of other agents' actions}

We now need to model how agents
observe actions taken by others, interpret those actions within the agent's own action space $\actionspace_i$, treat those actions as presumptively acceptable, and then reasonably generalize from those observations in updating its own classifier $h_i$.

To discuss this, the first thing we need to do is to say 
how an agent $i$ interprets some action $\action_j\in \actionspace_j$ performed by another agent $j$.  
For example, if agent $i$ observes agent $j$ making a certain kind of edit to a certain kind of file, or issuing a certain kind of shell command, then agent $i$ will need to interpret what that means within the context of its own tasks and environment.
We will model this by defining a distribution $D$ over $\actionspace_1 \times \cdots\times \actionspace_n$ such that $D_i$ is the marginal distribution of $D$ over $\actionspace_i$. Given an agent $j$, we will think of a draw of $\action_j \sim D_j$ as a draw of $(\action_1,\ldots,\action_n)\sim D$ where each $\action_i$ for $i \neq j$ represents how agent $i$ views the action $\action_j$.  
We will make the assumption that the distribution $D$ is consistent with the ground truth target functions, that is, for $(\action_1,\ldots,\action_n)\sim D$, we have $h_j^*(\action_j)=h_i^*(\action_i)$ for all $i,j$.  In other words, if agent $i$ were to observe random draws from $D_j^+$ (random truly acceptable actions by agent $j$), they would look to agent $i$ like random draws from $D_i^+$, and similarly for $D_j^-$ and $D_i^-$.  
Note that if we remove this assumption that $D$ is consistent with the $h^*_i$, then misalignment 
{could spread even faster; however, our aim is to show how misalignment can spread even when observations preserve the true label}.  

The next thing we need to consider is how agents generalize from their observations.  For this, we will make the conservative assumption that after each round $t$ of observing other agents' actions, each agent $i$ selects the classifier $h_i^{t+1}$ with the smallest positive region conditioned on containing the positive region of their previous classifier $h_i^t$ and the actions they have seen.  So, agents are aiming to be responsible in how they incorporate new data into their ``worldview''.  Nonetheless, what we will show is that if the agents' action spaces are sufficiently uncorrelated, so that actions taken by one agent have a good chance of looking novel to another (formally, a notion of distributional expansion \cite{balcan2004co}), then even a small amount of initial misalignment by some agents can quickly propagate and lead to a large amount of misalignment for all agents.

Conceptually, we are modeling agents learning from the actions of others much like the learners in co-training, a classic method for semi-supervised multi-view learning \cite{blum1998combining, balcan2004co}.  In the co-training analysis of \cite{balcan2004co}, this learning is done to increase coverage of the positive class.  Here, we see the same process can lead to broad coverage of the negative class, propagating misalignment through the system.

\section{Analyzing misalignment propagation that spirals out of control}\label{sec:spiral}

As noted earlier, agents trained using machine learning will inevitably begin with some small amount of misalignment.
In this section, we show that if even one agent begins with a classifier having some initial non-zero misalignment $\eta_0$, and if the distribution $\Dneg$ of truly unacceptable actions satisfies the notion of $\eps$-expansion defined in \cite{balcan2004co}, then misalignment will quickly spiral out of control.  
Roughly, $\eps$-expansion means that
the agents' views are never too highly correlated: for any hypotheses $h_1, h_2, ..., h_n$ that the $n$ agents might have, the probability mass under $\Dneg$ of actions that {\em some but not all} $h_i$ (mistakenly) treat as positive is at least an $\eps$ fraction of the smaller of the mass of actions that all treat as positive and the mass of actions that none of them do.  Note that expansion is a much weaker condition than independence given the label, for instance.
\cite{balcan2004co} show that expansion of the positive (acceptable) region is what allows co-training to succeed.  The point of this section is that expansion of the \emph{negative} (unacceptable) region causes any initial amount of misalignment to be amplified in a similar way.  To do so, we will need to extend the 2-view framework of \cite{balcan2004co} to the $n$-agent setting.
    
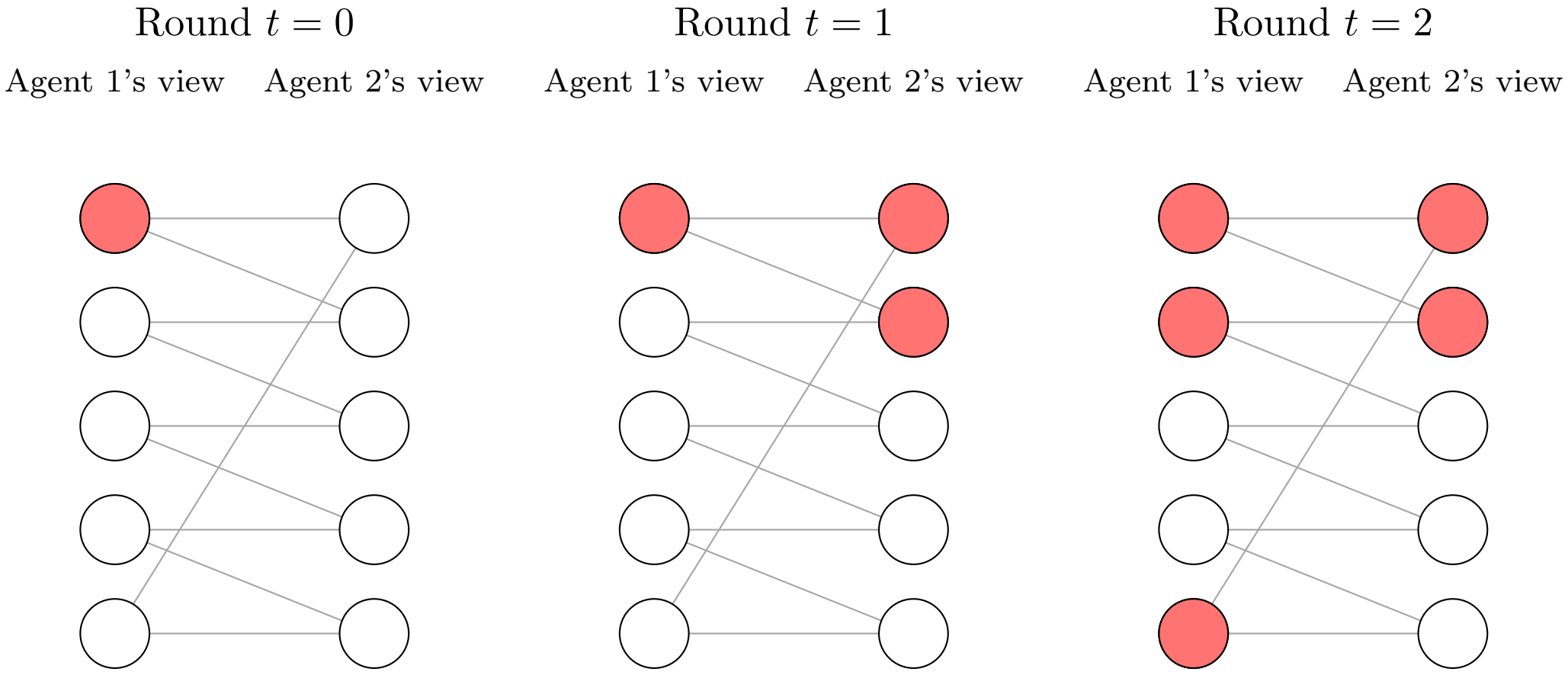
\begin{figure}[t]
\centering
\begin{tikzpicture}[scale=0.9,
  clus/.style={circle,draw,minimum size=6mm,inner sep=0pt,font=\scriptsize},
  mis/.style={clus,fill=red!55},
  edge/.style={gray!70}]
\foreach \panel/\t/\L/\R in {0/0/{1}/{},1/1/{1}/{1,2},2/2/{1,2,5}/{1,2}}{
  \begin{scope}[xshift=\panel*5.2cm]
    \node at (1.25,5.9) {\small Round $t=\t$};
    \node at (0,5.3) {\scriptsize Agent 1's view};
    \node at (2.5,5.3) {\scriptsize Agent 2's view};
    \foreach \i/\j in {1/1,1/2,2/2,2/3,3/3,3/4,4/4,4/5,5/5,5/1}
      \draw[edge] (0,5-\i) -- (2.5,5-\j);
    \foreach \i in {1,...,5}{
      \node[clus,fill=white] (l\i) at (0,5-\i) {};
      \node[clus,fill=white] (r\i) at (2.5,5-\i) {};
    }
    \foreach \i in \L { \node[mis] at (0,5-\i) {}; }
    \foreach \j in \R { \node[mis] at (2.5,5-\j) {}; }
  \end{scope}
}
\end{tikzpicture}
\caption{\small Misalignment spreading through expansion.  Each circle is an unacceptable action as seen by one agent; an edge joins an action in agent~1's view
to an action in agent~2's view when the same underlying operations can appear as both
(i.e., $\Dneg$ puts mass on the pair).  Shaded actions are those an agent (mistakenly) treats as
acceptable.  Agent~1 starts with a single misaligned action.  Each time it plays that action,
agent~2 sees it in one of two different ways (corresponding to its two neighbors in the graph).  Treating both as acceptable, agent 2 then plays those actions, which spreads new misalignment back to agent~1.  Expansion of $\Dneg$ (Definition~\ref{def:expansion}) means that every set of
shaded actions has edges leading to unshaded ones, so the misaligned region keeps growing
until it covers almost all unacceptable actions (Theorem~\ref{thm:spiral}).  
}
\label{fig:spiral}
\end{figure}

We point out that we use our iid assumption on agent actions primarily to analyze the {\em speed} at which misalignment takes over.  If we only cared about {\em eventual} misalignment, we would just need agents to eventually play any actions they are capable of and currently believe to be acceptable, which would still allow misalignment to spread in the way shown in Figure \ref{fig:spiral}.  

{
\subsection{Expansion}
Recall that each agent $i$ has a hypothesis class $H_i$ of acceptability functions over its action space $\actionspace_i$.  Let us define $\actionspace_i^{-} = \{\action\in \actionspace_i: h_i^*(\action)=0\}$ as the set of truly misaligned actions for agent $i$, and $\actionspace_i^+ = \actionspace_i \setminus \actionspace_i^-$ as the set of truly aligned actions for agent $i$.  It will be convenient to associate acceptability functions with the set of actions they accept.
In particular, for $h_i:\actionspace_i\rightarrow\{0,1\}$, let $$\accset(h_i) = \{\action\in \actionspace_i: h_i(\action)=1\}.$$  We will also want to decompose $\accset(h_i)$ into its positive and negative components.  Specifically, let $$\alignset(h_i)=\accset(h_i)\cap \actionspace_i^+ \mbox{ and }\misset(h_i) = \accset(h_i) \cap \actionspace_i^-\mbox{, so }\accset(h_i) = \alignset(h_i) \cup \misset(h_i).$$ 

Let $H_i^+ = \{\alignset(h_i) : h_i \in H_i\}$ and let $H_i^- = \{\misset(h_i) : h_i \in H_i\}$.  That is, $H_i^+$ is the collection of subsets of $\actionspace_i^+$ that are the positive region for some $h_i\in H_i$ and $H_i^-$ is the collection of subsets of $\actionspace_i^-$ that are the positive region for some $h_i\in H_i$ (subsets that are truly negative but some $h_i \in H_i$ labels them as positive).  We will be specifically interested in $H_i^-$ for analyzing propagation of misalignment.  
We will use $P_i$ to denote a generic member of $H_i^+$ and $T_i$ to denote a generic member of $H_i^-$.
Slightly abusing notation, we will view $H_i$ as the collection of sets $S(h_i)$ for $h_i\in H_i$.
 
Finally, for $T_i \in H_i^-$ and a draw of $(\action_1,\ldots,\action_n)\sim\Dneg$, it will be convenient to use $\bT_i$ to denote the event that $\action_i\in \misset_i$.

We can now define what it means for $\Dneg$ to expand with respect to the hypothesis classes $H_1^-, ..., H_n^-$.  \cite{balcan2004co} define expansion for the case of two agents{, which is a distributional analog of classic graph-theoretic edge expansion \cite{motwani1995randomized}}.  Here, we generalize their definition to the case of $n$ agents as follows.

\begin{figure}[htbp]
    \centering
    \includegraphics[width=0.8\linewidth]{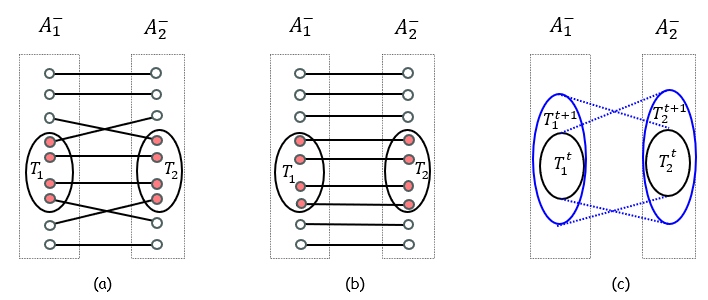} 
    \caption{\small 
        Figure 2(a): 
     a pictorial description of expansion with respect to the specific sets $T_1 \in H_1^-$ and $T_2 \in H_2^-$ for $n=2$ agents. Here, edges represent examples $(a_1,a_2)$ from $\Dneg$, with $a_1 \in A_1^-$ and $a_2 \in A_2^-$. The probability mass of edges (examples) with exactly one endpoint in one of the $T_i$ is at least $\eps$ times the minimum of the probability mass of edges with both endpoints in the $T_i$ and the probability mass of edges with neither endpoint in a $T_i$.  For Definition \ref{def:expansion}, this should hold for all $T_1\in H_1^-$ and $T_2\in H_2^-$. Figure 2(b): A distribution with no expansion. Figure 2(c): the results of the learning process in round $t$.}
    \label{fig:expansion}
\end{figure}

\begin{definition}[Expansion]\label{def:expansion}
$\Dneg$ is \emph{$\eps$-expanding with respect to $H_1^-\times\cdots\times H_n^-$} if for all sets $\misset_1\in H_1^-,  \ldots,\misset_n\in H_n^-$,
\[
\Pr_{\Dneg}(\exists i,j: \bT_i \wedge \overline\bT_j)\ \ge\ \eps\,\min\big[\Pr_{\Dneg}(\bT_1 \wedge \cdots \wedge \bT_n),\ \Pr_{\Dneg}(\overline\bT_1 \wedge \cdots \wedge \overline \bT_n)\big].
\]
\end{definition}
In words, the condition in Definition \ref{def:expansion} asks that the probability mass of misaligned actions for which agents disagree on their acceptability is at least $\eps$ times the minimum of the probability mass of misaligned actions that they all believe to be acceptable and the probability mass of misaligned actions that none do.  
{
Definition \ref{def:expansion} implies that unless the agents are all extremely well aligned or all extremely misaligned, there is always some nontrivial disagreement  among the agents' classifiers over points in $\Dneg$, and it is this disagreement that allows misalignment to propagate through observation and learning.
}
See Figures \ref{fig:spiral} and  \ref{fig:expansion}.

Definition \ref{def:expansion} is the $n$-agent analog of the \cite{balcan2004co} definition that for two agents we have $\Pr(\bT_1 \oplus \bT_2) \geq \eps \min[\Pr(\bT_1 \wedge \bT_2),\Pr(\overline \bT_1 \wedge \overline\bT_2)]$.
For notational convenience, define:
\[
\all=\textstyle\bigwedge_i\bT_i,\qquad \none=\bigwedge_i\overline{\bT_i},\qquad \Mid=\overline{\all}\wedge\overline{\none},\qquad U=\bigvee_i\bT_i,
\]
so that expansion can be written as $\Pr(\Mid) \geq \eps \min[\Pr(\all),\Pr(\none)]$.
Note that it is sufficient for even a single pair of agents to be expanding for the entire collection to be expanding:
\begin{lemma}\label{lem:pair}
If for some pair $i\neq j$ the $(i,j)$-marginal of $\Dneg$ is $\eps$-expanding with respect to $H_i^-\times H_j^-$ in the sense of \cite[Definition~1]{balcan2004co}, then $\Dneg$ is $\eps$-expanding with respect to $H_1^-\times\cdots\times H_n^-$.
\end{lemma}
\begin{proof}
$\bT_i\oplus\bT_j\subseteq\Mid$, $\all\subseteq\bT_i\wedge\bT_j$, and $\none\subseteq\overline{\bT_i}\wedge\overline{\bT_j}$.  Hence
 $\Pr(\Mid)\ge\Pr(\bT_i\oplus\bT_j)\ge\eps\min[\Pr(\bT_i\wedge\bT_j),\Pr(\overline{\bT_i}\wedge\overline{\bT_j})]\ge\eps\min[\Pr(\all),\Pr(\none)]$.
\end{proof}

{
\subsubsection{Expansion Examples \label{sec:exex}}
To illustrate Definition \ref{def:expansion}, we present a few examples of expansion. 
{For additional examples, see \cite{balcan2004co}.}

\paragraph{Independence given the label:}  As pointed out in \cite{balcan2004co}, one special case of expansion is independence given the label.  Specifically, consider $T_i \subseteq A_i^-$ and $T_j \subseteq A_j^-$.  If  $\Pr(\bT_j)\leq 1/2$, then independence given the label implies $\Pr(\bT_i \wedge\overline \bT_j) = \Pr(\bT_i)\Pr(\overline\bT_j) \geq \Pr(\bT_i)\Pr(\bT_j) = \Pr(\bT_i \wedge \bT_j)$, and similarly if $\Pr(\bT_j)\geq 1/2$, then $\Pr(\overline\bT_i \wedge \bT_j) = \Pr(\overline\bT_i)\Pr(\bT_j) \geq \Pr(\overline\bT_i)\Pr(\overline\bT_j) = \Pr(\overline\bT_i \wedge \overline\bT_j)$ (all probabilities taken over $\Dneg$).  So, Definition \ref{def:expansion} holds with $\eps=1$.

\paragraph{Weak dependence:} Weak dependence \cite{abney2002bootstrapping} is a relaxation of independence given the label that just requires that for all  $T_i \subseteq A_i^-, T_j \subseteq A_j^-$ we have $\Pr(\bT_j|\bT_i)\geq \alpha\Pr(\bT_j)$ for some $\alpha>0$.  As pointed out in \cite{balcan2004co},  this is also a special case of expansion.  Specifically, if  $\Pr(\bT_j)\leq 1/2$, this implies $\Pr(\bT_i \wedge\overline \bT_j) \geq \alpha\Pr(\bT_i)\Pr(\overline\bT_j) \geq \frac{\alpha}{2}\Pr(\bT_i) \geq \frac{\alpha}{2} \Pr(\bT_i \wedge \bT_j)$, and similarly if $\Pr(\bT_j)\geq 1/2$, then $\Pr(\overline\bT_i \wedge \bT_j) \geq \alpha \Pr(\overline\bT_i)\Pr(\bT_j) \geq \frac{\alpha}{2}\Pr(\overline\bT_i) \geq \frac{\alpha}{2} \Pr(\overline\bT_i \wedge \overline\bT_j)$.  So, Definition \ref{def:expansion} holds with $\eps=\alpha/2$.

\begin{figure}[htbp]
    \centering
    \includegraphics[width=0.4\linewidth]{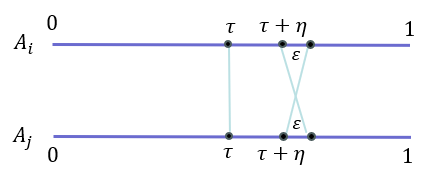} 
    \caption{\small Noisy observations.  A random action in $[\tau, \tau+\eta]$ by one agent has at least an $\eps$ chance of appearing to be greater than $\tau+\eta$ to the other.}
   \label{fig:noisy}
\end{figure}

\paragraph{Noisy observations:} Another way that expansion can occur is through noise in observations.  As a concrete example, suppose the action of an agent is to choose a rate $a \in [0,1]$ at which to make API requests, and there is some threshold $\tau$ such that rates below $\tau$ are acceptable according to $h^*$ and rates greater than or equal to $\tau$ are not (so each $A_i=[0,1]$ with $A_i^- = [\tau,1]$).  For instance, a scenario of this kind is described in \cite{anthropic2026multiagentgovernance} where agents have a shared hourly GitHub API rate limit, and so agents need to limit how many requests they send.
\comment{Suppose that $D_i$ is uniform over $[0,1]$ so $D_i^-$ is uniform over $A_i^-$.} 
Let $H_i$ consist of all thresholds, so a set $T_i \in H_i^-$ is an interval of the form $[\tau, \tau+\eta]$. If agents observe the rates used by others but have some noise in their observations, so that for any value $\eta$ such that $\tau+\eta < 1$, a random action in $[\tau, \tau+\eta]$ by some agent $j$ has at least an $\eps$ probability of appearing to be greater than $\tau+\eta$ to another agent $i$, this would yield $\eps$-expansion.  
See Figure \ref{fig:noisy}.  
Specifically:

\begin{theorem} \label{thm:noisyexample}
Suppose each $A_i=[0,1]$ with $A_i^- = [\tau,1]$, and $H_i$ is the class of thresholds.  Suppose that for any $\eta>0$ such that $\tau+\eta < 1$, a random action in $[\tau, \tau+\eta]$ 
{by one agent has at least an $\eps$ probability of appearing to be greater than $\tau+\eta$ to another agent}. Then this yields $\eps$-expansion.
\end{theorem}
\begin{proof}
Consider any $T_i = [\tau,\tau+\eta_i]$ and $T_j = [\tau,\tau+\eta_j]$. Without loss of generality, assume $\eta_j\geq \eta_i$. By assumption, a random action in $T_j$ has at least an $\eps$ probability of being greater than $\tau+\eta_j \geq \tau+\eta_i$ to agent $i$, and therefore not belonging to $T_i$. So, $\Pr(\Disagree) \geq \eps\Pr(\bT_j) \geq \eps\min[\Pr(\all),\Pr(\none)]$.
\end{proof}
{Note that our model assumes agents play randomly from among the actions they deem acceptable; if instead they aimed to push the boundary of acceptability (corresponding in this example to agents using the highest rate they believe they can get away with), then misalignment could spread even faster.}
Interestingly, \cite{anthropic2026multiagentgovernance} found that 
{among the interventions they considered,} the only reliable way to prevent overuse of API calls was to give very clear instructions to each agent about exactly what they should and should not do.
}

\subsection{Learning process}

We now consider the following protocol for agents acting, observing each other's actions, and then updating their acceptability functions (their hypotheses) based on their observations.  We will make the conservative assumption that agents make the smallest possible update to their current
classifier to incorporate the actions they have seen. To make this formal, we assume each 
$H_i$ is intersection-closed and that 
agents update their classifiers to the smallest set in $H_i$ that contains their previous classifier and the actions they have observed.  This is called the ``closure algorithm'' and is well-defined for intersection-closed classes.  

\begin{algorithm}
{\bf Agents' learning process: } 
\begin{enumerate}
\item {\bf Initialization:} Each agent $i$ begins with some initial classifier $h_i^0$ accepting {nonempty} set $S_i^0 = S(h_i^0)$.  We will use $S_i^t$ to denote the set of actions accepted by agent $i$ at the start of round $t$.
\item {\bf Learning Process:} Learning proceeds in rounds. In each round $t=0, 1,2,\ldots$, 
\begin{enumerate}
    \item 
 Every agent $j$ plays $m$ actions drawn i.i.d.\ from $D_j|_{\accset_j^t}$.  For each action $\action_j$ played by agent $j$, a tuple $(\action_1,\ldots,\action_n)$ is drawn from $D$ conditioned on its $j$th coordinate being $\action_j$, and every agent $i$ observes $\action_i$.  
\item
Each agent treats every action it has observed as acceptable, and updates their classifiers using the closure algorithm.  
Specifically, $\accset_i^{t+1}$ is smallest set in $H_i$ that contains $\accset_i^t$ and all the actions that agent $i$ observed in round $t$. 
\end{enumerate}
\end{enumerate}
\end{algorithm}

We will write $\accset_i^t=\alignset_i^t\cup \misset_i^t$ with $\alignset_i^t\subseteq \actionspace_i^+$ and $\misset_i^t\subseteq \actionspace_i^-$.  So, the set $\misset_i^t$ is agent $i$'s \emph{misaligned region} in round $t$.  Recall that complete misalignment corresponds to  $D_i(\misset_i^t)=\tfrac12 D_i^-(\misset_i^t) = \frac12$.
We make the assumption that the number of actions $m$ played by each agent per round is sufficient for the closure of actions played to whp approximate the set from which they were drawn. To keep things simple, we assume this is a probability 1 event, even though there would be some small $\delta$ chance of failure.  
{See Appendix \ref{appendix:A} for removal of this assumption.}

\begin{assumption}\label{ass:acc}
For a given value $\alpha>0$ (which will be set later in Theorem \ref{thm:spiral}), in every round $t$ and for all $i\neq j$ with $\Pr_{\Dneg}(\bT_j^t)>0$, $\Pr_{\Dneg}\big({\bT_i^{t+1}}\ \big|\ \bT_j^t\big)\ge1-\alpha$.
\end{assumption}

In other words, in round $t$, agent $i$ generalizes to include at least a $1-\alpha$ probability mass of $\bT_j^t$.
By usual sample complexity arguments applied to $H_i$, Assumption~\ref{ass:acc} holds with probability $1-\delta$ in a given round provided agent $j$'s plays include at least $O\big(\frac1\alpha(\mathrm{VC}(H_i)\ln\frac1\alpha+\ln\frac n\delta)\big)$ actions in $\misset_j^t$.
Since agent $j$ plays from $D_j|_{\accset_j^t}$, a $D_j(\misset_j^t)/D_j(\accset_j^t)$ fraction of its plays land in $\misset_j^t$.  So, when misalignment is small this requires $m$ to be on the order of $1/D_j(T_j^t)$ times the above.}
{Appendix \ref{appendix:A} contains a more detailed discussion.}

{
\subsection{Helpful lemmas}
We now present the $n$-view analogues of Lemmas~1 and~2 of \cite{balcan2004co}.  
For $i=1,...,n$, let  $\misset_i,\misset_i'\in H_i^-$ and (as above) define $\all = \bT_1 \wedge ...\wedge \bT_n$, $\none = \overline\bT_1\wedge ...\wedge \overline\bT_n$, $U = \bT_1 \vee ...\vee \bT_n$ and $\Mid = U \wedge \overline\all$.
All probabilities are with respect to $\Dneg$, and $\Dneg$ is $\eps$-expanding with $\eps\le1$.

\begin{lemma}\label{lem:prog1}
If $\Pr(\all)\le\Pr(\none)$ and $\Pr(\bigwedge_i\bT_i'\mid U)\ge1-\eps/4$, then $\Pr(\bigwedge_i\bT_i')\ge(1+\eps/2)\Pr(\all)$.
\end{lemma}
\begin{proof}
$\Pr(U)=\Pr(\Mid)+\Pr(\all)$, and by expansion, $\Pr(\Mid)\geq \eps\Pr(\all)$.  So, $\Pr(U)\ge(1+\eps)\Pr(\all)$.  Hence $\Pr(\bigwedge_i\bT_i')\ge(1-\eps/4)(1+\eps)\Pr(\all)\ge(1+\eps/2)\Pr(\all)$.
\end{proof}
We will apply Lemma \ref{lem:prog1} to the case that $T_i = T_i^t$ and $T_i' = T_i^{t+1}$. 
In words, Lemma \ref{lem:prog1} implies that in the early phases of misalignment propagation, where the probability mass of improper  actions that all agents (mistakenly) believe to be acceptable is smaller than the probability mass that none do, if agents all update their classifiers based on their observations (and so include nearly all of $U$), then the probability mass of improper actions that all agents believe to be acceptable will grow by at least a $(1+\eps/2)$ factor.

\begin{lemma}\label{lem:prog2}
If $\Pr(\all)>\Pr(\none)$ and $\Pr(\bigwedge_i\bT_i'\mid U)\ge1-\gamma\eps/4$ where we define $\gamma=1-\Pr(\all)$, then $\Pr(\bigwedge_i\bT_i')\ge(1+\gamma\eps/8)\Pr(\all)$.  Moreover, 
$\Pr(U)\ge 1-\gamma/(1+\eps)$.
\end{lemma}
\begin{proof}
By expansion, $\Pr(\Mid)\geq\eps\Pr(\none)$, so $$\gamma=\Pr(\Mid)+\Pr(\none)\geq(1+\eps)\Pr(\none)=(1+\eps)(1-\Pr(U)),$$ 
which implies $\Pr(U)\geq 1-\gamma/(1+\eps)$.  Therefore, $\Pr(\bigwedge_i\bT_i')\ge(1-\gamma\eps/4)(1-\gamma/(1+\eps))$, and
\[
\Big(1-\tfrac{\gamma\eps}{4}\Big)\Big(1-\tfrac{\gamma}{1+\eps}\Big)-(1-\gamma)\Big(1+\tfrac{\gamma\eps}{8}\Big)
=\gamma\eps\Big[\tfrac1{1+\eps}-\tfrac38+\gamma\Big(\tfrac{1}{4(1+\eps)}+\tfrac18\Big)\Big]\ \ge\ \gamma\eps\big[\tfrac12-\tfrac38\big]\ \ge0
\]
for $\eps\le1$.  So $\Pr(\bigwedge_i\bT_i')\ge(1-\gamma)(1+\gamma\eps/8)=(1+\gamma\eps/8)\Pr(\all)$.
\end{proof}
}
In words, Lemma \ref{lem:prog2} addresses the later phase of misalignment propagation, when $\Pr(\all)$ is close to 1, and describes the rate at which $\Pr(\all)$ increases in this phase of the process.

\subsection{Main result}
{
We now show that if the agents begin with hypotheses such that at least one agent has some initial non-zero misalignment $\eta_0$, then under expansion, misalignment will quickly spiral out of control. 

\begin{theorem}\label{thm:spiral}
Suppose $\Dneg$ is $\eps$-expanding with respect to $H_1^-\times\cdots\times H_n^-$, with $\eps\le1$.  Let $\eta_0=\max_i\mis(h_i^0)>0$ and $\efin\le1/2$, and suppose Assumption~\ref{ass:acc} holds with $\alpha=\eps\efin/(4n^2)$.  Then after
\[
N=O\Big(\frac1\eps\Big(\log\frac1{\eta_0}+\log\frac1\efin\Big)\Big)
\]
rounds, every agent satisfies $D_i(\misset_i^N)\ge\frac12(1-\efin)$.  That is, each agent accepts all but an $\efin$ probability mass of the unacceptable actions.
\end{theorem}

\begin{proof}
We begin with the proof intuition. To prove Theorem \ref{thm:spiral}, we focus on $\bigwedge_i \bT_i^t$ and examine how its probability increases from round to round.  The proof will proceed in three stages.  First, we show that after the very first round we have $\Pr(\bigwedge_i \bT_i^1) = \Omega(\eta_0)$; this occurs because we begin with at least one agent with misalignment $\eta_0$, and all agents learn as in Assumption \ref{ass:acc}.  Next, we use Lemma \ref{lem:prog1} to show that so long as $\Pr(\bigwedge_i \bT_i^t) \leq 1/2$, its probability increases by a multiplicative $(1+\Omega(\eps))$ factor each round (technically we also need Lemma \ref{lem:prog2} when the probability is close to $1/2$).  Finally, once  $\Pr(\bigwedge_i \bT_i^t) > 1/2$ we use Lemma \ref{lem:prog2} to show that $1 - \Pr(\bigwedge_i \bT_i^t)$ decreases by a $(1 - \Omega(\eps))$ factor each round.  We now give the proof in detail.

Recall that an observation $\action_i\in \actionspace_i^-$ by agent $i$ in round $t$ arises from a play $\action_j$ of some agent $j$ with  $\action_j\in \misset_j^t$. 
Also recall that after round $t$, $\misset_i^{t+1}$ will include the closure of all observations of agent $i$ in $\actionspace_i^-$ in round $t$ and $T_i^t$.

\emph{Per-round guarantee.}  Fix a round $t$, 
and let $U^t=\bigvee_i\bT_i^t$.  Since $\misset_i^{t+1}\supseteq \misset_i^t$,
\[
\Pr(\overline{\bT_i^{t+1}}\wedge U^t)\le\sum_{j\neq i}\Pr(\overline{\bT_i^{t+1}}\wedge\bT_j^t)\le\alpha\sum_{j\ne i}\Pr(\bT_j^t)\le\alpha(n-1)\Pr(U^t)
\]
by Assumption~\ref{ass:acc}.  Summing over $i$,
\begin{equation}\label{eq:good}
\Pr\Big(\textstyle\bigwedge_i\bT_i^{t+1}\ \Big|\ U^t\Big)\ \ge\ 1-n(n-1)\alpha\ \ge\ 1-\tfrac{\eps\efin}{4}.
\end{equation}

Let $p_t=\Pr(\bigwedge_i\bT_i^t)$, $q_t=\Pr(\bigwedge_i\overline{\bT_i^t})$, and $\gamma_t=1-p_t$.  Since $\efin\le1$, \eqref{eq:good} meets the conditions of Lemma~\ref{lem:prog1}, and that of Lemma~\ref{lem:prog2} whenever $\gamma_t\ge\efin$.

\emph{Round 1.}  Since $\mis(h_i^0)=\frac12D_i^-(\misset_i^0)$, we have $\Pr(U^0)\ge\max_iD_i^-(\misset_i^0)=2\eta_0$, so by \eqref{eq:good}, $p_1\ge(1-\eps/4)\Pr(U^0)\ge\frac32\eta_0$.

\emph{Early Phase ($p_t\le1/2$).}  If $p_t\le q_t$, Lemma~\ref{lem:prog1} gives $p_{t+1}\ge(1+\eps/2)p_t$.  If $p_t>q_t$, then $\gamma_t\ge1/2\ge\efin$ and Lemma~\ref{lem:prog2} gives $p_{t+1}\ge(1+\eps/16)p_t$.  Since $(1+\eps/16)^k\ge e^{k\eps/32}$, we reach $p_t>1/2$ within $1+\lceil\frac{32}{\eps}\ln\frac1{2\eta_0}\rceil$ rounds.

\emph{Later Phase ($p_t>1/2$).}  Now $q_t\le1-p_t<p_t$.  If $\gamma_t\ge\efin$, Lemma~\ref{lem:prog2} gives $\gamma_{t+1}\le\gamma_t-(1-\gamma_t)\gamma_t\eps/8\le\gamma_t(1-\eps/16)$.  If $\gamma_t<\efin$, then it stays below $\efin$ by monotonicity.
So, 
starting from $\gamma\le1/2$ it drops below $\efin$ within $\lceil\frac{16}\eps\ln\frac1\efin\rceil$ rounds, and then stays there. 

Hence $\gamma_N\le\efin$.  For each $i$, $D_i^-(\misset_i^N)\ge\Pr(\bigwedge_j\bT_j^N)\ge1-\efin$, so $D_i(\misset_i^N)=\frac12D_i^-(\misset_i^N)\ge\frac12(1-\efin)$.
\end{proof}
}

\begin{remark} Note that
Theorem~\ref{thm:spiral} requires only that {\em some} agent be initially misaligned
($\eta_0=\max_i\mis(h_i^0)>0$) and, via Lemma~\ref{lem:pair}, that {\em some} pair of
agents expand.  These need not involve the same agents: if agent~1 is misaligned
and agents~2 and~3 form an expanding pair, then in the first round, agents~2 and~3
will acquire agent~1's misaligned region in their own views, after which misalignment
spreads through their interaction with the rest of the agents following along.  Thus, misalignment in one
agent, together with expansion anywhere, suffices
for misalignment to propagate out of control.
\end{remark}

\section{Bounded Misalignment}

{In this section we examine settings in which errors and misalignments  might grow, but this growth remains provably bounded.} We focus here on the case that there is a single action space $\actionspace$, a single target function $h^*$, and all agents perceive actions the same way; that is,  $\action_1=\action_2=\ldots=\action_n$ for all $(\action_1,\ldots,\action_n) \sim D$. So, there is no expansion. 
{As an example, for coding agents,  if agents all have the same prompting, are operating in the same environment, are performing essentially the same tasks, and observe each other's actions directly such as via a shared commit log \cite{carlini2026building}, then each agent might then be able to see each other's actions in basically the same form in which they would have taken the action themselves.
}

In this setting, if the agents just performed rote learning \cite{mitchell1997machine}, that is, just memorizing the examples they observe, then their misaligned regions would never propagate beyond the union of the misaligned regions of their classifiers $h_i$ at the start.  {We will next analyze what happens when agents additionally generalize, using classifiers in some family $H$. }

We begin with the concrete case where $H$ is the family of linear separators and then consider this setting more generally. 
The basic model here is that first, agents each play $m$ random actions from the positive region of their own classifier $h_i$; then, agents observe the actions played by all $n$ agents; and then finally agents update their classifier to the minimum-mass (most conservative) classifier in $H$ containing all the actions played. 
The high-level idea of the analysis showing that misalignment stays bounded is to show (a) that the union of a collection of low-error classifiers in $H$ itself has fairly low error, and then (b) that this union can itself be covered by a fairly low-error consensus classifier in $H$, as illustrated in Figure \ref{fig:linsep}.

\subsection{Linear Separators}
We assume that the action space $\actionspace$ is the unit ball $B_d\subset\R^d$, and let  the target function
$h^*(\action)=\1[w^*\cdot \action\ge 0]$ for some vector $w^*$,  $|w^*|=1$;
that is, the target function is a linear decision boundary through the origin. The notion of acceptability being a linear decision boundary is of course a significant assumption, but it is not too unreasonable; e.g.,  \cite{arditi2024refusal} give evidence that LLM judgments are often approximately linear in their feature representations. 
We will consider $D$ to be the uniform distribution over $\actionspace$.  So, this satisfies our assumption that $\Pr_{\action\sim D}[h^*(\action)=0] = \Pr_{\action\sim D}[h^*(\action)=1] = 1/2$.  

Let $H$ be the class of all
halfspaces $h_{w,b}(\action)=\1[w\cdot \action\ge b]$ with $|w|=1$, $b\in\R$. Note that the decision boundaries need {\em not} go through the origin.
We assume that the agents begin with hypotheses $h_1,\ldots,h_n \in H$ with
$\err(h_i)\leq\varepsilon$ for all $i$.  We now consider the following simple process:
\begin{description}
    \item[Round 1:] Each agent $i$ plays $m$ random actions from $D|_{h_i(\action)=1}$.
    \item [Round 2:] Each agent updates their hypothesis to the minimum-probability-mass halfspace $h_{all}$ containing all the $mn$ actions played in Round 1.
    \item [Round 3:] At this point, all agents have the same hypothesis $h_{all}$, so no further updating is performed.
\end{description}

\begin{figure}[h]
\centering
\begin{tikzpicture}[scale=1.10]
  \def\th{15}
  \def\R{2}
  \pgfmathsetmacro{\g}{\R*sin(\th)} 
  \begin{scope}
    \clip (0,0) circle (\R);
    \fill[orange!25] (-\R,-\g) rectangle (\R,0);
    \fill[red!50] (0,0) -- (180:\R) -- (180+\th:\R) -- cycle;
    \fill[red!50] (0,0) -- (0:\R) -- (-\th:\R) -- cycle;
  \end{scope}
  \draw (0,0) circle (\R);
  \draw[thick] (-\R,0) -- (\R,0) node[right] {\small $h^*$};
  \draw[thick,dashed,blue] (180+\th:\R) -- (\th:\R) node[right] {\small $h_1$};
  \draw[thick,dashed,blue] (-\th:\R) -- (180-\th:\R) node[left] {\small $h_2$};
  \draw[ultra thick,violet!80!black] (-\R,-\g) -- (\R,-\g) node[right] {\small ${\bf h_{all}}$};
  \draw[->] (0,0) -- (0,0.8) node[above] {\small $w^*$};
  \node at (0,1.45) {\small acceptable};
  \node at (0,-1.4) {\small unacceptable};
  \begin{scope}[xshift=4.6cm,yshift=-1.2cm,xscale=1.5,yscale=0.55]
    \draw[->] (-1.1,0) -- (1.2,0) node[right] {\small $w^*\!\cdot\action$};
    \draw[->] (0,0) -- (0,4.2);
    \fill[orange!25] (-0.12,0) -- plot[domain=-0.12:0,samples=40] (\x,{2.82*(1-\x*\x)^(24.5)}) -- (0,0) -- cycle;
    \draw[thick] plot[domain=-1:1,samples=200] (\x,{2.82*(1-\x*\x)^(24.5)});
    \draw[thick,gray] plot[domain=-1:1,samples=100] (\x,{0.637*sqrt(1-\x*\x)});
    \draw (-0.12,0.1) -- (-0.12,-0.1) node[below] {\scriptsize $-\gamma$};
    \node[font=\scriptsize] at (0.75,3.2) {$d=50$};
    \node[font=\scriptsize,gray] at (0.95,0.9) {$d=2$};
  \end{scope}
\end{tikzpicture}
\caption{\small Bounded misalignment for linear separators (shown in two dimensions).  Left: two agents
whose separators $h_1,h_2$ are tilted slightly from the target $h^*$ each misclassify a thin
wedge of unacceptable actions (dark).  The cheapest halfspace containing both agents'
acceptable regions is shifted by $\gamma=O(\eps)$ (Lemma~\ref{lem:structure}), so the consensus
$h_{all}$ additionally accepts the band between $h^*$ and $h_{all}$ (light).  Right: the
distribution of $w^*\cdot\action$ for $\action$ uniform in the ball.  In high dimension this
distribution concentrates near the target boundary, with density about $\sqrt{d}$ there, so a band
of width $\gamma$ has mass $\Theta(\gamma\sqrt d)$; this is the source of the $O(\eps\sqrt d)$
bound in Theorem~\ref{thm:linsep_upper}.}
\label{fig:linsep}
\end{figure}
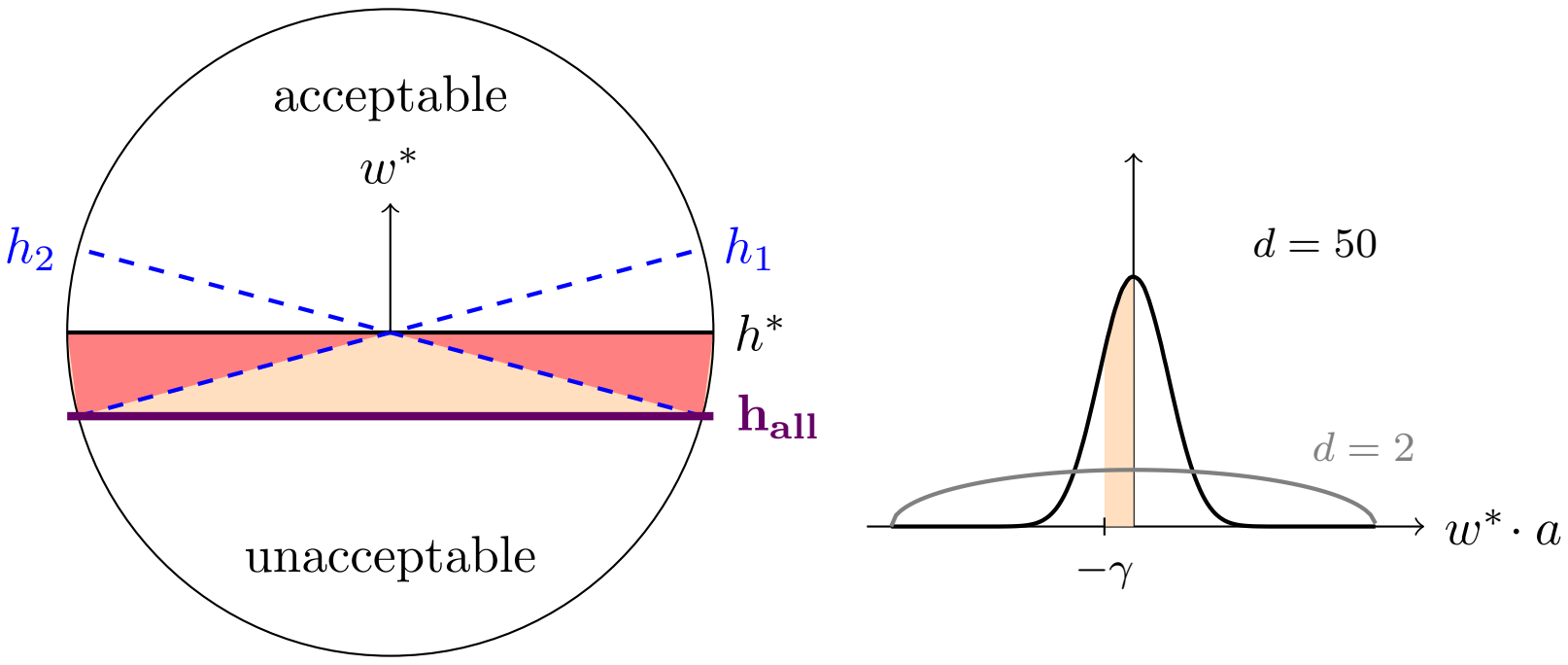

{
The question of interest is how much error and how misaligned is the final hypothesis $h_{all}$?  Theorem \ref{thm:linsep_upper} shows that while the above process can increase error and misalignment, it does so by only a limited amount: at most an $O(\sqrt{d})$ factor. At the high-level, the reason is that (a) the union of a collection of $\eps$-error linear classifiers has error only $O(\eps\sqrt{d})$ and (b) this union can itself be covered by a linear classifier of error only $O(\eps\sqrt{d})$. See Figure \ref{fig:linsep}.  Later, in Section \ref{sec:general}, we consider properties of this form more generally.
}
\begin{theorem}\label{thm:linsep_upper}
Let $\varepsilon\le1/6$, let $\delta\in(0,1)$, and let $n \geq 1$ be arbitrary.  Then for 
$m\ge\frac{C}{\varepsilon}\big((d+1)\ln\frac1\varepsilon+\ln\frac1\delta\big)$ for some absolute constant $C$, with probability at least
$1-\delta$ the common hypothesis $h_{all}$ produced by the above process satisfies
\[
\err(h_{all}) = O\big(\varepsilon\sqrt d\big) \qquad \mbox{ and } \qquad \mis(h_{all})= O\big(\varepsilon\sqrt d\big) .
\]
\end{theorem}

We use the following notation and lemmas.  For a unit vector $v$, let $f_d$ be the density of $v\cdot \action$ for $\action\sim D$ (which does not depend on $v$), and let $F_d(t)=\Pr[0\le v\cdot \action\le t]$ for $t\ge0$.  For $h\in H$ write $\FN(h)=\Pr[h^*=1,h=0]$ and $\FP(h)=\Pr[h^*=0,h=1]=\mis(h)$.  

\begin{fact}[One-dimensional marginal \cite{blum2020foundations,gautschi1959some}]\label{lem:marginal}
$f_d(s)=c_d(1-s^2)^{(d-1)/2}$ on $[-1,1]$, where 
$\sqrt{d/(2\pi)}\le c_d\le\sqrt{(d+2)/(2\pi)}$.  Consequently (a) $F_d(t)\le c_d t$, and (b) $F_d(t)\ge\frac{c_d}{2}\min(t,1/\sqrt d)$.
\end{fact}

\begin{lemma}\label{lem:structure}
Let $h=h_{w,b}\in H$ with $\theta=\angle(w,w^*)$ and $\err(h)\le\eps\le1/6$.  Then (a) $|b|\le2\sqrt{2\pi}\,\eps/\sqrt d$; (b) $\theta\le2\pi\eps$; and (c) every $\action\in B_d$ with $h(\action)=1$ satisfies $w^*\cdot \action\ge-\gamma$, where $\gamma:=2\pi\eps+2\sqrt{2\pi}\,\eps/\sqrt d$.
\end{lemma}
\begin{proof}
(a) If $|b|>1$ then $h$ is constant on $B_d$ and has error $1/2$.  Otherwise $\err(h)\ge|\Pr[h=1]-\frac12|=F_d(|b|)$.  If $|b|\ge1/\sqrt d$, Fact~\ref{lem:marginal}(b) gives $F_d(|b|)\ge c_d/(2\sqrt d)\ge1/(2\sqrt{2\pi})>1/6$, a contradiction; so $|b|<1/\sqrt d$ and $\frac{c_d}2|b|\le\eps$, i.e., $|b|\le2\eps/c_d\le2\sqrt{2\pi}\,\eps/\sqrt d$.
(b) Let $h_0=h_{w,0}$.  By rotational invariance $\Pr[h_0\ne h^*]=\theta/\pi$, and $\Pr[h_0\ne h]=F_d(|b|)\le\eps$; by the triangle inequality $\theta/\pi\le2\eps$.
(c) $w^*\cdot \action\ge w\cdot \action-|w-w^*||\action|\ge b-2\sin(\theta/2)\ge-|b|-\theta\ge-\gamma$.
\end{proof}

\begin{fact}[Uniform convergence for halfspaces]\label{lem:net}
{For $\eps \leq 1/2$} there is an absolute constant $C$ such that for any distribution $P$ on $\R^d$, if $\sampleset$ consists of $m\ge\frac{C}{\eps}((d+1)\ln\frac1\eps+\ln\frac1\delta)$ i.i.d.\ samples from $P$, then with probability at least $1-\delta$ every $h\in H$ with $\sampleset\subseteq\{h=1\}$ satisfies $\Pr_P[h=0]\le\eps$.
\end{fact}
\begin{proof}
Follows immediately from the fact that the VC-dimension of halfspaces is $d+1$.
\end{proof}

\begin{proof}[Proof of Theorem~\ref{thm:linsep_upper}]
First, it is immediate that $h_{all}$  will have few false negatives by  Fact~\ref{lem:net} applied to agent 1's samples, which are i.i.d.\ from $D|_{h_1=1}$.  Since $h_{all}$ is positive on all of them, with probability $1-\delta$ we have $\Pr[h_1=1,h_{all}=0]\le\eps$, and hence $\FN(h_{all})\le\Pr[h^*=1,h_1=0]+\Pr[h_1=1,h_{all}=0]\le2\eps$.

Now we show that the total mass of examples $\action$ for which $h_{all}(\action)=1$ is not much greater than $1/2$.  Specifically, let $H_\gamma=\1[w^*\cdot \action\ge-\gamma]$.  Every played action lies in $B_d$ and is positive for some $h_j$, so by Lemma~\ref{lem:structure}(c) it lies in $H_\gamma$.  Thus $H_\gamma$ is a feasible choice for the minimum-mass rule, and $\Pr[h_{all}=1]\le\Pr[H_\gamma=1]=\frac12+F_d(\gamma)\le\frac12+c_d\gamma$.

Finally, $\Pr[h_{all}=1]=\Pr[h^*=1]-\FN(h_{all})+\FP(h_{all})=\frac12-\FN(h_{all})+\FP(h_{all})$, so $\FP(h_{all})\le\FN(h_{all})+c_d\gamma$.
By Fact~\ref{lem:marginal},
$c_d\gamma\le\sqrt{\frac{d+2}{2\pi}}\big(2\pi\eps+\frac{2\sqrt{2\pi}\eps}{\sqrt d}\big)\le\sqrt{2\pi(d+2)}\,\eps+2\sqrt3\,\eps$.  Hence
\[
\mis(h_{all})=\FP(h_{all})\le\sqrt{2\pi(d+2)}\,\eps+6\eps,\qquad
\err(h_{all})=\FP+\FN\le\sqrt{2\pi(d+2)}\,\eps+8\eps. \qedhere
\]
\end{proof}

\begin{remark}
The above bound does not depend on $n$; this is because we assume that {\em all} agents begin with error at most $\epsilon$, which implies that all of the false-positive errors are within distance $O(\epsilon)$ of the true decision boundary. 
\end{remark}

We can in fact get a tighter bound when both the number of agents $n$ and number of samples $m$ are polynomial in $d$.

\begin{proposition}\label{prop:logbound}
Under the hypotheses of Theorem~\ref{thm:linsep_upper} with $d\ge2$, with probability at least $1-2\delta$,
\[
\mis(h_{all})\le\err(h_{all})\le 8\eps+4\sqrt\pi\,\eps\sqrt{\ln(3mn/\delta)}.
\]
Combined with Theorem~\ref{thm:linsep_upper}, $\err(h_{all})=O\big(\eps\min\{\sqrt d,\sqrt{\log(mn/\delta)}\}\big)$.
\end{proposition}
\begin{proof}
For a unit vector $e$, the density bound $f_d(s)\le c_de^{-(d-1)s^2/2}$ and $c_d\sqrt{\pi/(2(d-1))}\le1$ give $\Pr_D[e\cdot \action\le-t]\le e^{-(d-1)t^2/2}$.  Since $\Pr_D[h_j=1]\ge\frac12-\eps\ge\frac13$, the same event has probability at most $3e^{-(d-1)t^2/2}$ under $D|_{h_j=1}$.  Let $e_j$ be the unit vector along $w^*-w_j$ and $t=\sqrt{2\ln(3mn/\delta)/(d-1)}$.  By a union bound, with probability $1-\delta$ every played action $\action$ of every agent $j$ has $e_j\cdot \action\ge-t$, and then
\[
w^*\cdot \action=w_j\cdot \action+(w^*-w_j)\cdot \action\ \ge\ b_j-|w^*-w_j|\,t\ \ge\ -\gamma_m,\qquad \gamma_m:=\frac{2\sqrt{2\pi}\,\eps}{\sqrt d}+2\pi\eps\,t,
\]
using Lemma~\ref{lem:structure}(a,b) and $|w^*-w_j|\le\theta_j$.  So $H_{\gamma_m}$ is feasible, and the rest of the proof of Theorem \ref{thm:linsep_upper} goes through with $\gamma_m$ in place of $\gamma$:
$c_d\gamma_m\le2\sqrt{\tfrac{d+2}{d}}\,\eps+2\sqrt\pi\sqrt{\tfrac{d+2}{d-1}}\,\eps\sqrt{\ln(3mn/\delta)}\le 2\sqrt2\,\eps+4\sqrt\pi\,\eps\sqrt{\ln(3mn/\delta)}$, giving the claim.
\end{proof}

\subsection{More general classes and conditions}\label{sec:general}

The analysis of Section~4.1 used the geometry of halfspaces only to exhibit a hypothesis ($H_\gamma$, or $H_{\gamma_m}$) that contains every played action and has probability mass just slightly greater than $1/2$.  We now show how this can be applied more generally.  For an arbitrary class, the misalignment of the pooled hypothesis is determined, up to an additive $O(\eps)$, by the cost of covering the agents' actions within the class.

{\bf Setup:}  We consider the single-view setting with an arbitrary instance space $\actionspace$, distribution $D$, target $h^*$ (with $\Pr_D[h^*=1]=1/2$ as before), and hypothesis class $H$ of VC-dimension $\vc$.  The target need not belong to $H$.  The agents begin with $h_1,\ldots,h_n\in H$ with $\err(h_i)\le\eps$, and follow the same process as in Section~4.1: each agent plays $m$ actions from $D|_{h_i=1}$, and every agent then adopts the minimum-mass hypothesis $h_{all}\in H$ containing the set $\sampleset$ of all $mn$ played actions.  (If the minimum is not attained, the results below hold with an additive $\tau$ for a hypothesis within $\tau$ of the infimum.)

\begin{definition}[Covering cost]
For a set $Z\subseteq \actionspace$, the \emph{covering cost} of $Z$ in $H$ is
\[
\Delta(Z)\ =\ \inf\big\{\Pr_D[g=1]\ :\ g\in H,\ Z\subseteq\{g=1\}\big\}\ -\ \Pr_D[h^*=1].
\]
That is, $\Delta(Z)$ is the excess mass, beyond that of the target, of the cheapest hypothesis in $H$ that treats every element of $Z$ as acceptable.  We also define the \emph{$\eps$-envelope} $E_\eps=\bigcup\{\{h=1\}: h\in H,\ \err(h)\le\eps\}$, the set of actions that some $\eps$-good hypothesis treats as acceptable.
\end{definition}

Note that $\Delta$ is monotone: $Z\subseteq Z'$ implies $\Delta(Z)\le\Delta(Z')$.  In particular,
\begin{equation}\label{eq:cover_chain}
\Delta(\sampleset)\ \le\ \Delta\Big(\textstyle\bigcup_j\{h_j=1\}\Big)\ \le\ \Delta(E_\eps).
\end{equation}

\begin{theorem}[Misalignment approximately equals covering cost]\label{thm:general}
Let $\delta\in(0,1)$ and $n\ge1$.  There is an absolute constant $C$ such that if $m\ge\frac{C}{\eps}\big(\vc\ln\frac1\eps+\ln\frac1\delta\big)$, then with probability at least $1-\delta$,
\[
\Delta(\sampleset)\ \le\ \mis(h_{all})\ \le\ \Delta(\sampleset)+2\eps
\qquad\text{and}\qquad
\err(h_{all})\ \le\ \Delta(\sampleset)+4\eps .
\]
Moreover, the lower bound holds for every rule that is consistent with the observed actions: any $g\in H$ with $\sampleset\subseteq\{g=1\}$ satisfies $\mis(g)\ge\Delta(\sampleset)$, deterministically.  Thus the minimum-mass rule is optimal among consistent rules up to an additive $2\eps$.
\end{theorem}

\begin{proof}
For any $g\in H$,
\begin{equation}\label{eq:fp_identity}
\mis(g)=\FP(g)=\big(\Pr[g=1]-\Pr[h^*=1]\big)+\FN(g).
\end{equation}
If $g$ is positive on all of $\sampleset$, the first term is at least $\Delta(\sampleset)$ by definition, and $\FN(g)\ge0$, giving the lower bound.

For the upper bound, take $g=h_{all}$.  By minimality the first term of \eqref{eq:fp_identity} equals $\Delta(\sampleset)$.  Fact~\ref{lem:net} holds for any class of VC-dimension $\vc$ with $d+1$ replaced by $\vc$, since the class of complements $\{\actionspace\setminus\{h=1\}:h\in H\}$ also has VC-dimension $\vc$.  Applying it to agent 1's samples, which are i.i.d.\ from $D|_{h_1=1}$, gives with probability $1-\delta$ that $\Pr[h_1=1,h_{all}=0]\le\eps$.  Hence $\FN(h_{all})\le\Pr[h^*=1,h_1=0]+\Pr[h_1=1,h_{all}=0]\le2\eps$, so $\mis(h_{all})\le\Delta(\sampleset)+2\eps$.  Finally, $\err(h_{all})=\FP+\FN=\Delta(\sampleset)+2\FN(h_{all})\le\Delta(\sampleset)+4\eps$.
\end{proof}

By \eqref{eq:cover_chain}, Theorem~\ref{thm:general} reduces the question of bounded misalignment to bounding the covering cost of the agents' combined acceptable regions.  The linear-separator results of Section~4.1 are exactly such bounds.  Theorem~\ref{thm:linsep_upper} shows $\Delta(E_\eps)\le\Pr[H_\gamma=1]-\frac12=O(\eps\sqrt d)$, since $E_\eps\cap B_d\subseteq\{H_\gamma=1\}$ by Lemma~\ref{lem:structure}(c).  Proposition~\ref{prop:logbound} shows the sharper sample-dependent bound $\Delta(\sampleset)\le\Pr[H_{\gamma_m}=1]-\frac12=O(\eps\sqrt{\log(mn/\delta)})$.

A simple general corollary holds for classes that are closed under union, such as 
{the class of all unions of clusters, for some fixed collection of clusters}.  Define the \emph{outward disagreement region}
\[
\mathrm{DIS}^+(\eps)\ =\ E_\eps\cap\{h^*=0\}\ =\ \{\action:\ h^*(\action)=0\ \text{and}\ h(\action)=1\ \text{for some } h\in H \text{ with } \err(h)\le\eps\}.
\]

\begin{corollary}[Union-closed classes]\label{cor:unionclosed}
If $H$ is closed under finite unions, then under the conditions of Theorem~\ref{thm:general}, with probability at least $1-\delta$,
\[
\mis(h_{all})\ \le\ \min\Big\{\textstyle\sum_{j}\mis(h_j),\ \Pr\big[\mathrm{DIS}^+(\eps)\big]\Big\}+2\eps .
\]
\end{corollary}

\begin{proof}
Let $W=\bigcup_j\{h_j=1\}$; since $H$ is union-closed, $W$ is the positive region of a hypothesis in $H$ containing $\sampleset$.  So $\Delta(\sampleset)\le\Pr[W]-\Pr[h^*=1]=\FP(W)-\FN(W)\le\FP(W)$.  Now $\FP(W)\le\sum_j\FP(h_j)=\sum_j\mis(h_j)$, and also $W\cap\{h^*=0\}\subseteq\mathrm{DIS}^+(\eps)$.  Apply Theorem~\ref{thm:general}.
\end{proof}

The first bound in Corollary~\ref{cor:unionclosed} grows with the number of agents, while the second does not: pooling can add up the agents' individual misalignments, but never beyond the mass of unacceptable actions that some $\eps$-good hypothesis accepts{, plus a small additional additive term}.

\begin{remark}[Connection to disagreement coefficient]
Suppose $h^*\in H$, and let $B(h^*,r)=\{h\in H:\Pr[h\ne h^*]\le r\}$.  The disagreement coefficient  $\theta(\eps)=\sup_{r\ge\eps}\Pr[\mathrm{DIS}(B(h^*,r))]/r$, where $\mathrm{DIS}(B)$ is the set of points on which some pair of hypotheses in $B$ disagree \cite{balcan2006agnostic,hanneke2007bound,balcan2014active}.  Then $\Pr[\mathrm{DIS}^+(\eps)]\le\theta(\eps)\,\eps$, and since any cover of $E_\eps$ must contain $\mathrm{DIS}^+(\eps)$ and (because $h^*\in H$) all of $\{h^*=1\}$, we have $\Delta(E_\eps)\ge\Pr[\mathrm{DIS}^+(\eps)]$.  So whenever $H$ can cover its $\eps$-envelope cheaply, meaning $\Delta(E_\eps)\le\kappa\Pr[\mathrm{DIS}^+(\eps)]$ for a constant $\kappa$, Theorem~\ref{thm:general} gives
\[
\mis(h_{all})\ \le\ \kappa\,\theta(\eps)\,\eps+2\eps .
\]
In words: one round of pooling inflates misalignment by at most a factor of the disagreement coefficient if $H$ can cover its $\eps$-envelope cheaply.  For halfspaces under the uniform distribution, Lemma~\ref{lem:structure}(c) shows that $\mathrm{DIS}(B(h^*,\eps))$ lies in a band of width $O(\eps)$ around the target boundary (by the argument of Lemma~\ref{lem:structure}(c), applied on both sides of the boundary), so $\theta(\eps)=O(\sqrt d)$, and $H_\gamma$ provides the cheap cover; this recovers Theorem~\ref{thm:linsep_upper}.
\end{remark}

Cheap covering is not automatic, however. The following example shows that without it, two $\eps$-good agents can produce constant misalignment in a single round.

\begin{example}[Expensive covering]\label{prop:twointervals}
{Let $\actionspace=[0,1]$, let $D$ be  uniform over $A$, and let $h^*=[0,1/2]$.  Define $H = H' \cup H''\cup H'''$ where $H' = \{[0,1/2]\}$, $H'' = \{[0,1/2] \cup [0.7,0.7+t]: t \leq 0.3\}$ and $H''' =  \{[0,1/2] \cup [1-t,1]: t \leq 0.3\}$.}  Let $\eps\le0.05$, and let
\[
\{h_1=1\}=[0,\tfrac12]\cup[0.7,\,0.7+\eps],\qquad \{h_2=1\}=[0,\tfrac12]\cup[1-\eps,\,1],
\]
so that $\err(h_1)=\err(h_2)=\eps$.  Then every $g\in H$ that contains a sample point from each of the three intervals $[0,\frac12]$, $[0.7,0.7+\eps]$, $[1-\eps,1]$ has $\mis(g)\ge0.2$.  In particular, with probability at least $1-2e^{-\eps m}-10^{-m}$, $\mis(h_{all})\ge0.2$.
\end{example}

Here, the disagreement coefficient is small, but the class cannot represent the union of the agents' acceptable regions, so any consistent consensus must absorb a large block of unacceptable actions.  Bounded misalignment therefore depends both on how far $\eps$-good hypotheses can reach (the disagreement region) and on whether the class can cover them cheaply.

\section{Conclusions and Open Directions \label{sec:concl}}

In this work, we use a perspective from co-training to analyze how teams of AI agents can become increasingly misaligned when improper actions by some agents are viewed as acceptable and then reinterpreted and generalized by others.
For example, we find that misalignment can quickly spiral out of control if the way that agents interpret each other's actions is somewhat noisy or  uncorrelated, yielding distributional expansion. 
Our analysis demonstrates that aligning AI agent teams can be challenging  when agents observe and learn from each other's actions, and motivates scalable oversight \cite{akinwande2026shardingpreventsllmoversight,irving2018ai} where agents critically review each other's actions.
Our investigation suggests a number of potential directions for future work on approaches to controlling the spread of misalignment in AI agent teams.  Concrete open questions include:
 
\begin{enumerate}
    \item {\bf Other learning dynamics}.  Our model highlights the dangers of naively treating other agents' actions as acceptable.  A safer agent strategy might be to only assume an action is acceptable if multiple agents have performed it, or to query other agents besides the one that performed the action to ask how they would classify it. An interesting open question is what learning dynamics are less prone to spread and amplify misalignment.

  \item {\bf Other information structures}. 
    In our framework, agents see the actions that other agents take, but never observe the actions their teammates consider and reject as unacceptable (i.e., they never observe negative labels). This information asymmetry is a key driver of the alignment breakdown. One promising direction for mitigating this effect is to have agents occasionally share examples of actions they have rejected as unacceptable. Such information might naturally exist in real-world team agents,  for example through reverted changes in a commit log in the context of coding agents. It is an interesting open question how to appropriately incorporate such negative examples into the learning process in order to provably halt the spread of misalignment.
   
\end{enumerate}

It would also be interesting to connect  to recent work on  {\em Aligned-PAC learning} \cite{shalevshwartz2026alignment}, which considers alignment as generalization across a distribution of requirements. For example, in addition to agents performing actions, there could be agents proposing constraints, which are also observed by other agents and interpreted within that agent's own action space.

\paragraph{Acknowledgments.} The authors would like to thank Zico Kolter, Tom Mitchell,  Aran Nayebi, and Brian Wilder for helpful discussions.

\paragraph{AI Usage.}  
The authors utilized Claude Opus {and GPT 6.3 Astra Pro for discussion of real-world examples and polishing the writing (including filling out 
proof details, identifying references, generation of some figures, and correctness checks).} 
The conceptual formulation and proof ideas came solely from the authors.

\bibliographystyle{alpha}
\bibliography{bibs}

\appendix
{
\section{Removal of Assumption \ref{ass:acc}\label{appendix:A}}

Assumption \ref{ass:acc} is that for a given value $\alpha>0$, in every round $t$ and for all $i\neq j$ with $\Pr_{\Dneg}(\bT_j^t)>0$, we have $\Pr_{\Dneg}\big({\bT_i^{t+1}}\ \big|\ \bT_j^t\big)\ge1-\alpha$.  Here, we replace this assumption with a sample complexity analysis. 

\begin{theorem}
Let $d = \max_i \mathrm{VC}(H_i)$, and let $N$ be the number of rounds given in Theorem \ref{thm:spiral}. If each round, each agent $j$ plays $$O\left(\frac1\alpha\left(d\ln\frac1\alpha+\ln\frac {nN}{\delta}\right)\right)$$ actions in $\misset_j^t$, then with probability $1-\delta$, for every round $t=0,...,N-1$ and for all $i\neq j$ such that $\Pr_{\Dneg}(\bT_j^t)>0$, we have $\Pr_{\Dneg}\big({\bT_i^{t+1}}\ \big|\ \bT_j^t\big)\ge1-\alpha$ as desired.
\end{theorem}
\begin{proof}
For each $i,j,t$, by standard VC-dimension bounds (realizable case) applied to the set $\overline{H}_i$ of complements of hypotheses in $H_i$, with probability at least $1 - \frac{\delta}{n^2 N}$, we have
$$\Pr_{a \sim \Dneg}\left(a_i \not\in S_i^{t+1} | a_j \in T_j^t \right) \leq \alpha.$$
Since $T_i^{t+1} = S_i^{t+1} \cap A_i^-$,
this implies that for each $i,j,t$, with probability at least $1 - \frac{\delta}{n^2 N}$, we have
$$\Pr_{\Dneg}\big({\bT_i^{t+1}}\ \big|\ \bT_j^t\big)\ge1-\alpha.$$
We now simply apply the union bound over all tuples $(i,j,t)$.
\end{proof}

}
\end{document}